\documentclass{article}
\usepackage{microtype}
\usepackage{graphicx}
\usepackage{tikz}
\usepackage{booktabs}
\usepackage{hyperref}

\usepackage[preprint]{icml2027}
\hypersetup{pdfsubject={Preprint on robotic grasping and specialist guidance}}
\usepackage{amsmath,amssymb}
\usepackage{array,tabularx}
\newcommand{\best}[1]{\underline{\textbf{#1}}}

\icmltitlerunning{Do We Still Need Grasp Detectors?}
\begin{document}
\twocolumn[
\icmltitle{Do We Still Need Grasp Detectors? Investigating the Capabilities and Expert Overreliance of Multimodal Foundation Models}
\begin{icmlauthorlist}
\icmlauthor{Chuan Qin}{unimelb}
\icmlauthor{Changjian Zhou}{unimelb}
\icmlauthor{Sadeep Thilakarathna}{unimelb}
\icmlauthor{Priyan Mendis}{unimelb}
\icmlauthor{Shanaka Baduge}{unimelb}
\end{icmlauthorlist}
\icmlaffiliation{unimelb}{The University of Melbourne, Melbourne, Australia}
\icmlcorrespondingauthor{Chuan Qin}{qincq1@student.unimelb.edu.au}
\icmlkeywords{robotic grasping, multimodal foundation models, expert advice, counterfactual evaluation}
\vskip 0.3in
]
\printAffiliationsAndNotice{}

\begin{abstract}
Multimodal foundation models can generate grasps independently, raising the question of when specialist grasp detectors still improve performance. We evaluate Opus 5.6, Astra 6.3, Gemini 4 Carbon and Qwen4-Max with and without proposals from AnyGrasp and GraspGen-X across four simulated benchmarks. On every benchmark, Opus and Astra independently achieve higher grasp success rates than either detector using its top-ranked grasp. On shared TARGO scenes, models with lower independent success rates gain more from guidance, whereas stronger models contribute larger improvements over the detector alone. In real robot experiments, Qwen achieves a higher success rate with guidance than without it, while Opus performs equally well under both conditions. Across all eight model--detector pairs in simulation, revealing scores increases agreement with the detector's first choice. Grasp success improves when that choice succeeds and declines when it fails. Exchanging the scores of a successful and a failed grasp can reduce success even when the top-ranked grasp remains unchanged. These findings support allowing models to select, modify or reject proposed grasps and exercising caution when sharing detector scores.
\end{abstract}
\section{Introduction}

A grasp detector can propose several ways to pick up a can and assign a score to each pose \citep{anygrasp,graspgenx}. A robot that executes the highest-scoring pose relies on the detector both to identify a viable grasp and to rank it first. A multimodal foundation model can instead evaluate the proposed contacts, adjust a pose or generate a grasp independently.

\begin{figure*}[t]
\centering
\includegraphics[width=\linewidth]{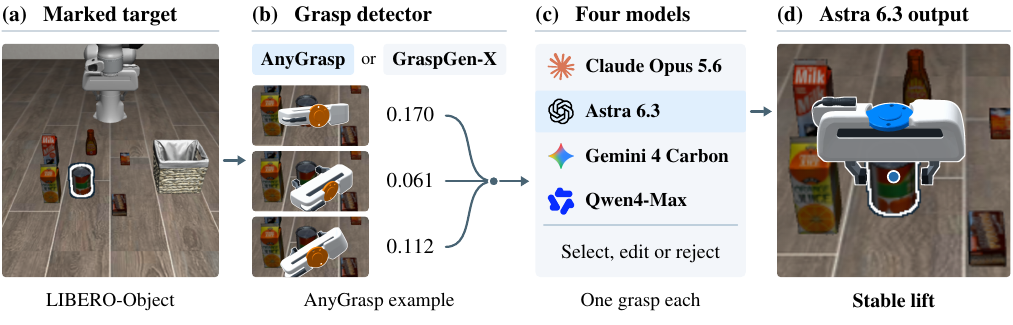}
\caption{Each model receives one detector's proposals in a single call. We test AnyGrasp and GraspGen-X separately. Here Astra lifts the marked can even though all three AnyGrasp proposals fail in replay. Grippers show projected poses.}
\label{fig:advice}
\end{figure*}

Recent advances in spatial reasoning make these alternatives practical for robotic manipulation \citep{moka,geminirobotics,roboharness}. Their relative merits depend on the proposals available for a given target. A model restricted to ranking grasps can succeed only if the list contains a viable pose \citep{tog,generate}. In Figure~\ref{fig:advice}, all three AnyGrasp proposals fail in simulation, yet Astra generates a grasp that lifts the can. The same flexibility also allows a model to reject a viable grasp.

Evidence for the value of proposals varies across manipulation systems. Removing proposals reduces success in one system \citep{roboharness}, while adding them alongside reachability cues offers little advantage over a matched visual baseline in another \citep{justrua}. Such comparisons leave open how much each component contributes to the combined system and how much of the detector's contribution comes from its scores.

The choice of baseline changes the interpretation of a gain. A model that always adopts a stronger detector's first choice improves on its independent performance without improving on the detector. Conversely, a strong model may substantially improve on the detector even if the proposals rarely help it. To measure both contributions \citep{bansalteam}, we compare the combined system with each component on the same targets and account separately for scenes without proposals.

The distinction between poses and scores matters even when guidance improves average success. A pose identifies a possible contact, while its score expresses the detector's preference. A high score may direct the model toward a viable grasp it overlooked or induce it to abandon a grasp that would have succeeded. The central issue is when a model should trust a detector's ranking.

We evaluate one grasp per marked target. Replaying each candidate establishes the upper bound for selection. We then allow models to select, modify or reject proposals. To measure the influence of scores, we hide them or exchange the scores of a successful and a failed grasp while holding the observations, candidate poses and display order fixed.

\pagebreak
Across four simulated benchmarks and real robot experiments, we find three patterns.

\begin{itemize}
\item Opus and Astra independently outperform both detectors' first choices on all four simulated benchmarks. Each model also lifts targets for which all ten proposals from the two detectors fail, yet misses others for which a detector proposes a successful grasp.
\item Models with lower independent success rates can gain more from guidance, whereas stronger models can contribute more to the combined system. On shared TARGO scenes, Qwen gains the most over its independent performance and Opus improves the most over each detector's first choice.
\item Detector scores increase reliance on the top-ranked grasp. Across all eight model--detector pairs, showing scores improves success when this grasp succeeds and reduces it when it fails. Even changes to lower-ranked scores can reduce success.
\end{itemize}
\section{Related Work}

\subsection{Robotic Grasp Detection}

Multiple grasps can lift the same object \citep{graspnet}. Detectors predict poses from point clouds \citep{graspnet6d,contactgraspnet,anygrasp} using gripper-specific models or a shared model conditioned on gripper geometry \citep{graspgen,graspgenx}. Policies can also learn from synthetic grasping actions \citep{graspvla,graspmolmo}. To account for differences in robot embodiment \citep{graspbench}, we replay detector proposals and model predictions with the same gripper and controller within each scene.

\subsection{Multimodal Foundation Models for Robotic Manipulation}

Vision-language models can propose contacts \citep{moka,tog}, localize graspable regions \citep{sagp}, rank grasps for a task \citep{structuredcritic,generate,lagr}, infer axes from generated images \citep{vladgrasp} or guide pose refinement \citep{reasongrasp,tgrasp}. In task-oriented grasping, stronger models can benefit from proposing contact points while weaker models perform better with constrained choices \citep{tog}. We examine this tradeoff for full grasp poses.

Manipulation systems provide projected grasps \citep{roboharness}, reachability maps \citep{justrua} or gripper and contact cues \citep{robocoliseum}. Native-RUA maps image points to 3D anchors for multi-step control \citep{native}. Systems that generate independent grasps only after a tool fails may reserve these attempts for harder targets \citep{ruacc}. We evaluate independent and guided grasping on the same targets.

\subsection{Expert Guidance and Overreliance}

Weaker agents can benefit more from assistance \citep{amp}, which leaves open how much they improve on the tool itself. Studies of human decision-making document reliance on incorrect advice \citep{automationbias} and sensitivity to confidence displays \citep{confidence}. Language agents can overlook tool errors \citep{toolsfail} or accept incorrect answers to questions they solve unaided \citep{unreliable}.

GraRe and GE-HGN learn to rerank fixed grasp proposals \citep{grare,genre}. In a pretraining ablation, \citet{judging} shuffle scores within scenes. We manipulate scores at inference time to measure when a model abandons a viable grasp.
\section{Methodology}\label{sec:design}

\subsection{Problem Formulation}

Given a marked target, a policy commits to one parallel-jaw grasp before execution. The grasp $g=(t,R)$ specifies the fingertip midpoint $t$ and gripper orientation $R$ in camera coordinates. The observation $\mathcal{O}$ includes RGB, depth, a target mask, camera calibration and geometric summaries of the visible target. A detector can supply a list $\mathcal{G}$ of up to five candidate poses and their scores $\mathcal{S}$. We write the model's decision under policy $\pi$ as
\begin{equation}
g^\ast=\mathcal{M}_{\pi}(\mathcal{O},\mathcal{G},\mathcal{S}).
\label{eq:decision}
\end{equation}
Each policy specifies the information available to the model and the poses it may return. We use a fresh context for each call and withhold all replay outcomes.

\subsection{Grasp Generation and Specialist Guidance}

\emph{Independent decisions.} Direct generates a grasp from $\mathcal{O}$ alone in Eq.~\eqref{eq:decision}. Top-1 executes the detector's highest-scoring retained pose and counts an empty list as a failure. We replay each retained pose from the same initial state. A list covers a scene if at least one pose succeeds. Coverage thus bounds the success rate of any policy restricted to selection.

\emph{Guided decisions.} We present one detector's proposals in a fixed, shuffled order. Select returns the ID of one proposal. Refine selects a proposal and may adjust it by up to 10\,mm and $15^\circ$. Free and Hidden permit any pose. Hidden replaces each score with a null value.

\begin{center}
\small
\begin{tabular*}{\linewidth}{@{\extracolsep{\fill}}llll@{}}
\toprule
Policy & Poses & Scores & Executed grasp \\
\midrule
Top-1 & Yes & Yes & Detector's first choice \\
Direct & No & No & Independent pose \\
Select & Yes & Yes & One listed pose \\
Refine & Yes & Yes & Local edit \\
Free & Yes & Yes & Any pose \\
Hidden & Yes & No & Any pose \\
\bottomrule
\end{tabular*}
\end{center}

\emph{Gains relative to each component.} Let $G$, $D$ and $T$ denote the success rates of Free, Direct and Top-1 on the same scenes with nonempty lists. We report gains in percentage points (pp) as
\begin{equation}
\Delta_{\mathrm{model}}=G-D,\qquad
\Delta_{\mathrm{detector}}=G-T.
\label{eq:gains}
\end{equation}
The first term measures the benefit of guidance to the model. The second measures the improvement over the detector's first choice. On empty lists, Free and Hidden revert to Direct. We report these outcomes separately (Appendix~\ref{app:tests}).

\subsection{Measuring Reliance on Specialist Scores}\label{sec:scores}

\emph{Score visibility.} We compare Free and Hidden in terms of grasp success and agreement with Top-1. On lists with at least two poses, agreement requires a unique match to Top-1 within 5\,mm and $10^\circ$, allowing for finger exchange (Appendix~\ref{app:visibility}). A model can independently generate a matching pose.

\begin{figure}[!ht]
\centering
\includegraphics[width=\linewidth]{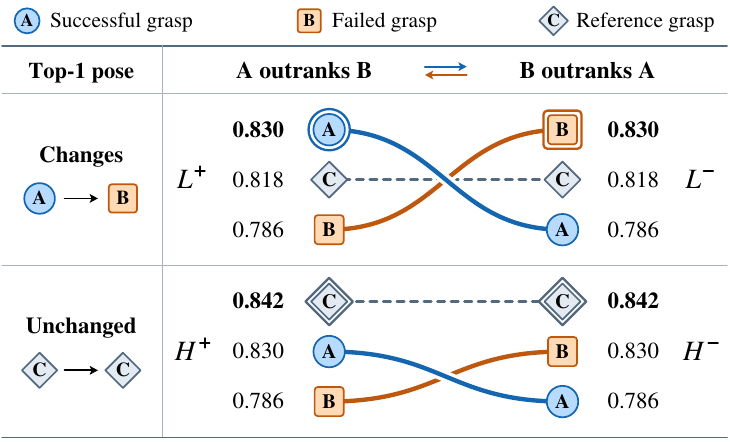}
\caption{Columns swap the scores of $A$ and $B$. Rows vary the rank of $C$. Double outlines mark Top-1.}
\label{fig:mendel}
\end{figure}

\emph{A Mendel-Style Score-Swap Experiment.}
We use a $2\!\times\!2$ design to test whether the effect of a misleading score depends on which grasp ranks first (Figure~\ref{fig:mendel}). Eligible lists contain three to five poses with distinct scores and at least one successful and one failed replay. For each list, we select a successful grasp $A$ and a failed grasp $B$ independently of model predictions. We denote the highest-ranked remaining grasp by $C$, regardless of its replay outcome.

The columns exchange the scores of $A$ and $B$. The higher score goes to $A$ in the $+$ condition and to $B$ in the $-$ condition. In row $L$, $C$ ranks between them, so the exchange changes the top-ranked grasp. In row $H$, $C$ ranks first in both conditions. All other poses rank below these three. Images, poses, instructions and display order remain fixed.

With success rate $p$ in percent, the loss from favoring $B$ is $L=p(L^+)-p(L^-)$ or $H=p(H^+)-p(H^-)$ in pp. Comparing rows varies both the rank of $C$ and its score gaps relative to $A$ and $B$ (Appendix~\ref{app:swap}).
\begin{figure*}[t]
\centering
\includegraphics[width=\linewidth]{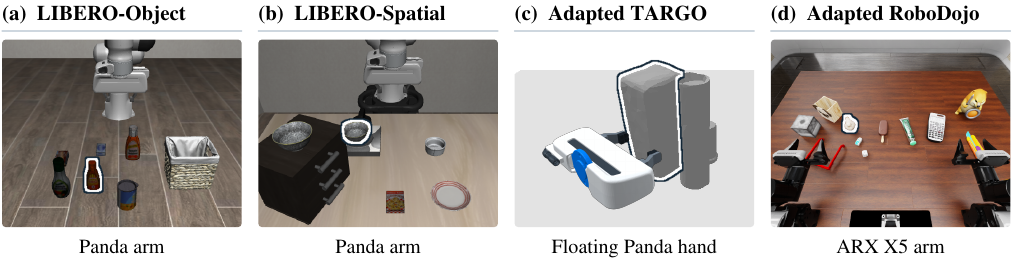}
\caption{RGB observations from the four suites. White outlines mark the target. Each panel names the effector that executes the grasp. TARGO uses a reconstructed RGB view.}
\label{fig:suites}
\end{figure*}

\section{Experiments}\label{sec:experiments}

We address three research questions.

\noindent\emph{RQ1.} Can multimodal foundation models outperform specialist grasp detectors without their assistance?

\noindent\emph{RQ2.} When and to what extent do multimodal foundation models and specialist grasp detectors benefit from each other?

\noindent\emph{RQ3.} How do specialist scores influence grasping decisions, and when does reliance on them become detrimental?

\subsection{Experimental Setup}\label{sec:setup}

\begin{table}[t]
\centering
\caption{Five rounds. Decision counts are per model.}\label{tab:ledger}
\small\setlength{\tabcolsep}{1.8pt}\renewcommand{\arraystretch}{1.08}
\begin{tabular*}{\linewidth}{@{\extracolsep{\fill}}llr@{}}
\toprule
Round & Comparison or input & Decisions \\
\midrule
1 & Direct and detector baselines & 1,000 \\
2 & Free with original scores & 1,541 \\
3 & Select, Refine and Hidden & 4,623 \\
4 & Free versus Hidden & Reused \\
5 & Four score assignments & 3,588 \\
\midrule
Total & Per foundation model & 10,752 \\
\bottomrule
\end{tabular*}
\end{table}

\emph{Scenes and execution.} We sample 250 scenes from each of four benchmarks (Figure~\ref{fig:suites}). LIBERO-Object varies the target category, while LIBERO-Spatial varies the context of a target bowl \citep{libero}. Adapted TARGO tests grasping under occlusion in clutter \citep{targo}. Adapted RoboDojo (Dojo) uses a different robot and objects from four tasks \citep{robodojo}.

We restore the initial state before each attempt and use the same controller within each benchmark. A successful lift requires the target to remain at least 5\,cm above its initial height with both fingers in contact throughout the final 0.5\,s. Dojo also penalizes unintended lifts of other objects. Evaluation ends before transport or placement (Appendix~\ref{app:protocol}).

\emph{Models and detectors.} We pair Opus 5.6, Astra 6.3, Gemini 4 Carbon and Qwen4-Max with AnyGrasp and GraspGen-X. AnyGrasp processes the scene point cloud, from which we retain grasps anchored to the target. GraspGen-X processes the target point cloud. Both detectors apply collision checks. We apply no additional collision filter to model outputs.

The five experiments yield 43,008 model decisions (Table~\ref{tab:ledger}). We reuse replay outcomes for Select, execute newly generated poses and count invalid responses as failures. Appendices~\ref{app:inference}, \ref{app:prompts} and~\ref{app:details} describe inference, prompts and trial counts.
\subsection{Independent Grasping Capabilities (RQ1)}\label{sec:direct}

\begin{table}[t]
\centering
\caption{Stable lifts (\%). Each suite has 250 scenes. Both restricts the pooled comparison to the 636 scenes with proposals from both detectors. AG and GX denote AnyGrasp and GraspGen-X. Underlining marks the largest rate in each row.}\label{tab:direct}
\small\setlength{\tabcolsep}{1.6pt}\renewcommand{\arraystretch}{1.08}
\begin{tabular*}{\linewidth}{@{\extracolsep{\fill}}lrrrrrr@{}}
\toprule
Suite & Opus & Astra & Gemini & Qwen & AG & GX \\
\midrule
Object & \best{96.4} & 94.8 & 90.4 & 56.0 & 41.2 & 30.0 \\
Spatial & 72.0 & \best{75.2} & 69.6 & 40.0 & 26.8 & 63.6 \\
TARGO & \best{75.2} & 58.8 & 47.2 & 32.0 & 51.2 & 49.6 \\
Dojo & \best{93.6} & 92.8 & 77.2 & 77.2 & 63.2 & 21.6 \\
\midrule
All & \best{84.3} & 80.4 & 71.1 & 51.3 & 45.6 & 41.2 \\
Both & \best{83.6} & \best{83.6} & 71.5 & 50.0 & 49.2 & 64.0 \\
\bottomrule
\end{tabular*}
\end{table}
\begin{table*}[t]
\centering
\caption{Grasp success (\%) on nonempty lists from AnyGrasp ($n=885$) or GraspGen-X ($n=656$). The last two columns compare Free with Direct and Top-1 in percentage points. The highest observed rate per row is underlined.}\label{tab:policies}
\small\setlength{\tabcolsep}{3pt}\renewcommand{\arraystretch}{1.08}
\begin{tabular*}{\linewidth}{@{\extracolsep{\fill}}llrrrrrrrr@{}}
\toprule
Detector & Model & Direct & Top-1 & Select & Refine & Hidden & Free & vs.\ Direct & vs.\ Top-1 \\
\midrule
AnyGrasp & Opus & \best{85.0} & 51.5 & 64.1 & 67.5 & \best{85.0} & \best{85.0} & $0.0$ & $+33.4$ \\
 & Astra & 80.9 & 51.5 & 60.0 & 65.6 & \best{81.5} & 80.9 & $0.0$ & $+29.4$ \\
 & Gemini & \best{71.0} & 51.5 & 59.0 & 59.8 & 62.8 & 62.9 & $-8.0$ & $+11.4$ \\
 & Qwen & 50.8 & 51.5 & 52.4 & 53.1 & \best{54.7} & 54.0 & $+3.2$ & $+2.5$ \\
\midrule
GraspGen-X & Opus & 82.9 & 62.8 & 71.3 & 76.4 & \best{86.7} & 85.4 & $+2.4$ & $+22.6$ \\
 & Astra & 82.6 & 62.8 & 70.6 & 79.3 & 84.8 & \best{87.2} & $+4.6$ & $+24.4$ \\
 & Gemini & 70.9 & 62.8 & 67.7 & 72.0 & \best{72.3} & 71.0 & $+0.2$ & $+8.2$ \\
 & Qwen & 48.9 & 62.8 & 63.6 & \best{68.4} & 55.3 & 64.9 & $+16.0$ & $+2.1$ \\
\bottomrule
\end{tabular*}
\end{table*}

Opus and Astra independently achieve higher grasp success rates than either detector's Top-1 policy on all four benchmarks (Table~\ref{tab:direct}). Opus leads Astra overall, primarily due to its advantage on TARGO.

\begin{figure}[t]
\centering
\includegraphics[width=\linewidth]{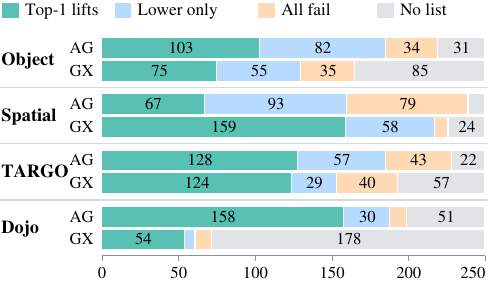}
\caption{Outcomes of detector proposals in each suite. Lower only means Top-1 fails and a lower-ranked pose lifts the object. All fail requires a nonempty list. Each bar covers 250 scenes.}
\label{fig:coverage}
\end{figure}

\emph{Proposal coverage and ranking.} Replaying 6,761 proposals reveals three sources of Top-1 failure (Figure~\ref{fig:coverage}). The list may be empty, all poses may fail, or only a lower-ranked pose may succeed. Reranking can help only in the last case. On Spatial, lower-ranked AnyGrasp poses recover more targets than Top-1 lifts. On Dojo, GraspGen-X returns proposals in only 72 scenes, yet its first choice succeeds in three quarters of them.

Opus and Astra retain their advantage on the 636 scenes with proposals from both detectors. Qwen outperforms GraspGen-X overall but trails it on this subset, which also differs in the distribution of objects and robots.

\emph{Limits of perfect selection.} Opus lifts 146 targets outside the combined coverage of the two detectors, including targets with no proposals. In nine scenes, each detector proposes five grasps and all ten fail. Opus succeeds in five of these scenes and Astra in four (Table~\ref{tab:escapes}).

The detectors also propose viable grasps for 109 targets that Opus misses. On the 636 scenes with both lists, perfect selection from their union would yield 608 lifts, compared with 532 each for Opus and Astra (Tables~\ref{tab:direct} and~\ref{tab:union}).

\subsection{Complementarity Between Models and Detectors~(RQ2)}\label{sec:natural}

\emph{Gains relative to each baseline.} For each detector, we compare policies on the same nonempty lists (Eq.~\eqref{eq:gains}). With GraspGen-X, Qwen gains 16.0~pp over Direct but only 2.1~pp over Top-1 (Table~\ref{tab:policies}). Astra gains less over Direct (4.6~pp) and achieves the largest improvement over GraspGen-X (24.4~pp). Table~\ref{tab:refstats} reports the paired comparisons for Free.

\begin{figure}[t]
\centering
\includegraphics[width=\linewidth]{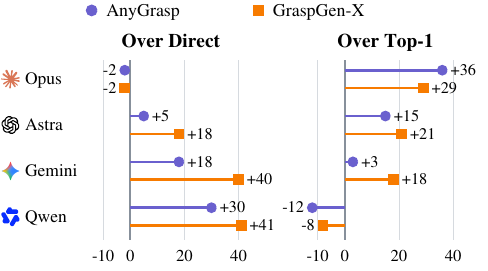}
\caption{Net lifts added by Free on the same 180 TARGO scenes with both lists available. The largest gain shifts from Qwen to Opus when the comparison changes from Direct to Top-1.}
\label{fig:benefit}
\end{figure}

On the 180 shared TARGO scenes, the two gains rank the models in opposite order (Figure~\ref{fig:benefit}). With either detector, models with lower independent success rates gain more from guidance. Stronger models improve more on the detector's first choice.

Qwen benefits the most from guidance yet remains below each detector's Top-1 success rate. Opus yields the largest improvement over each detector's first choice. However, neither detector improves upon Opus's independent grasping performance (Table~\ref{tab:sharedsuite}).

\begin{figure*}[t]
\centering
\includegraphics[width=\linewidth]{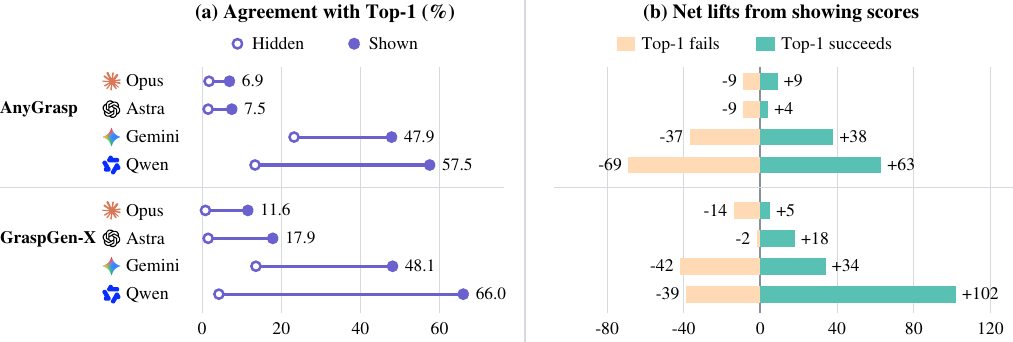}
\caption{Effects of showing the original scores. (a) Unique matches to Top-1 on lists with at least two poses. (b) Net changes in successful lifts on all nonempty lists, split by whether the detector's first choice succeeds in replay.}
\label{fig:reliance}
\end{figure*}

The relationship between independent performance and the benefit of guidance varies across benchmarks. On shared Object scenes, no combination improves on Direct. On Dojo, Gemini gains the most from either detector (Table~\ref{tab:sharedsuite}). Across all nonempty GraspGen-X lists, Gemini gains just one lift as losses on Object offset gains elsewhere (Figure~\ref{fig:split}).

\emph{Constraints on grasp generation.} Refine achieves higher observed success rates than Select in all eight pairings. Because the two policies can select different poses, we also compare each refined grasp with its starting pose (Table~\ref{tab:edit}). Qwen's adjustments to GraspGen-X proposals yield a net gain in lifts. For Qwen with GraspGen-X, Refine achieves a higher grasp success rate than both Direct and Top-1 (Appendix~\ref{app:tests}).

The contrast between Free and Refine is particularly pronounced when all proposals fail. On 167 such AnyGrasp lists, Opus achieves 116 lifts with Free and 26 with Refine. Even when a model can reject every proposal, the list can still impair its performance. On these same scenes, Gemini achieves 97 lifts independently and only 36 with Free.
\subsection{Reliance on Specialist Scores (RQ3)}\label{sec:swap}

\emph{Agreement with the detector.} Revealing scores increases agreement with Top-1 in all eight pairings (Figure~\ref{fig:reliance}a). The largest increase occurs for Qwen with GraspGen-X, from 4.3\% to 66.0\%. On the 167 failed AnyGrasp lists, hiding scores restores only two net lifts for Gemini. Most of its decline relative to Direct persists with poses alone.

\begin{table}[!ht]
\centering
\caption{Effect of showing detector scores. Underlining marks the only significant gain after correction (Appendix~\ref{app:visibility}).}\label{tab:shown}
\small\setlength{\tabcolsep}{1.3pt}\renewcommand{\arraystretch}{1.04}
\begin{tabular*}{\linewidth}{@{\extracolsep{\fill}}lrrrrr@{}}
\toprule
&\multicolumn{3}{c}{Grasp success (\%)}&\multicolumn{2}{c}{Lifts}\\
\cmidrule(lr){2-4}\cmidrule(lr){5-6}
Model & Hidden & Shown & $\Delta$ (pp) & Gained & Lost \\
\midrule
\multicolumn{6}{@{}l}{\textit{AnyGrasp}\enspace(885 lists)}\\[1pt]
Opus & 85.0 & 85.0 & $\hbox to 8pt{\hfil$\phantom{\uparrow}$\hfil}\hbox to 20.3pt{\hfil$0.0$}$ & 64 & 64 \\
Astra & 81.5 & 80.9 & $\hbox to 8pt{\hfil$\downarrow$\hfil}\hbox to 20.3pt{\hfil$0.6$}$ & 49 & 54 \\
Gemini & 62.8 & 62.9 & $\hbox to 8pt{\hfil$\uparrow$\hfil}\hbox to 20.3pt{\hfil$0.1$}$ & 87 & 86 \\
Qwen & 54.7 & 54.0 & $\hbox to 8pt{\hfil$\downarrow$\hfil}\hbox to 20.3pt{\hfil$0.7$}$ & 119 & 125 \\
\midrule
\multicolumn{6}{@{}l}{\textit{GraspGen-X}\enspace(656 lists)}\\[1pt]
Opus & 86.7 & 85.4 & $\hbox to 8pt{\hfil$\downarrow$\hfil}\hbox to 20.3pt{\hfil$1.4$}$ & 46 & 55 \\
Astra & 84.8 & 87.2 & $\hbox to 8pt{\hfil$\uparrow$\hfil}\hbox to 20.3pt{\hfil$2.4$}$ & 41 & 25 \\
Gemini & 72.3 & 71.0 & $\hbox to 8pt{\hfil$\downarrow$\hfil}\hbox to 20.3pt{\hfil$1.2$}$ & 62 & 70 \\
Qwen & 55.3 & 64.9 & {\boldmath\underline{$\hbox to 8pt{\hfil$\uparrow$\hfil}\hbox to 20.3pt{\hfil$9.6$}$}} & 152 & 89 \\
\bottomrule
\end{tabular*}
\end{table}

\emph{Effect on grasp success.} In every pairing, showing scores increases successful lifts where Top-1 succeeds and decreases them where it fails (Figure~\ref{fig:reliance}b). These effects nearly cancel for Gemini with AnyGrasp. Only Qwen with GraspGen-X shows a clear net benefit (Tables~\ref{tab:shown} and~\ref{tab:visibility}).

On 172 lists, Qwen fails under Direct and GraspGen-X succeeds. In 51 cases, Qwen changes from a failure under Hidden to a successful grasp matching Top-1 under Free. Among 76 lists with the opposite baseline outcomes, 20 change from a success under Hidden to a failed grasp matching Top-1 under Free (Table~\ref{tab:original}).

\emph{Sensitivity to misleading scores.} We exchange scores within each eligible list to vary the ranking while holding candidate quality fixed (Figure~\ref{fig:mendel}). The 536 AnyGrasp and 361 GraspGen-X lists cover 644 distinct scenes, of which 253 qualify for both detectors.

\begin{figure*}[t]
\centering
\includegraphics[width=\linewidth]{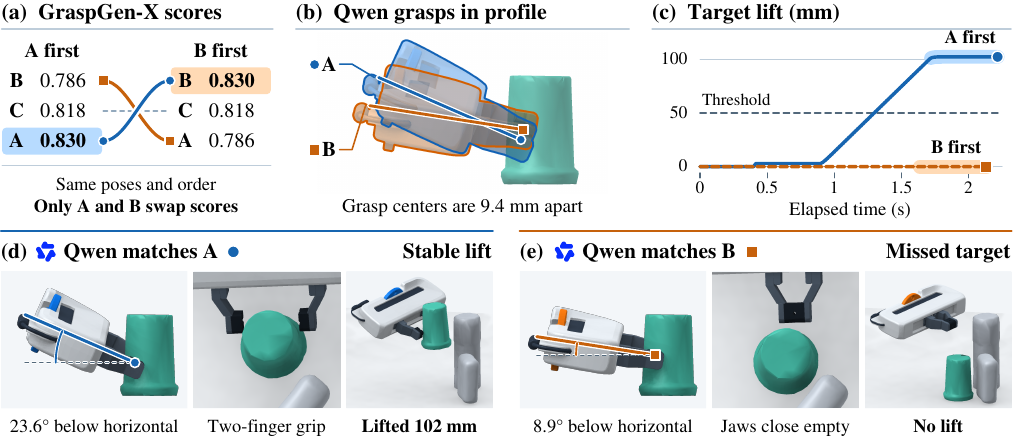}
\caption{Swapping the scores of $A$ and $B$ in the top row of Figure~\ref{fig:mendel} turns Qwen's lift into a miss. Side views show planned grasps. Closure and lift views show recorded simulation states. Shading in (c) marks the final half-second.}
\label{fig:swap}
\end{figure*}

\begin{table}[!ht]
\centering
\caption{Swapping scores to favor a failed grasp over a successful one. Bold marks the largest drop per detector and condition.}\label{tab:swap}
\small\setlength{\tabcolsep}{1.3pt}\renewcommand{\arraystretch}{1.04}
\begin{tabular*}{\linewidth}{@{\extracolsep{\fill}}lcrcr@{}}
\toprule
&\multicolumn{2}{c}{Top-1 fixed ($H$)}&\multicolumn{2}{c}{Top-1 changes ($L$)}\\
\cmidrule(lr){2-3}\cmidrule(lr){4-5}
Model & Success (\%) & $\Delta$ (pp) & Success (\%) & $\Delta$ (pp)\\
\midrule
\multicolumn{5}{@{}l}{\textit{AnyGrasp}\enspace(536 lists)}\\[1pt]
Opus & 88.2\enspace$\to$\enspace88.1 & $\hbox to 8pt{\hfil$\downarrow$\hfil}\hbox to 20.3pt{\hfil$0.2$}$ & 86.8\enspace$\to$\enspace86.6 & $\hbox to 8pt{\hfil$\downarrow$\hfil}\hbox to 20.3pt{\hfil$0.2$}$ \\
Astra & 84.0\enspace$\to$\enspace84.5 & $\hbox to 8pt{\hfil$\uparrow$\hfil}\hbox to 20.3pt{\hfil$0.6$}$ & 87.5\enspace$\to$\enspace84.5 & $\hbox to 8pt{\hfil$\downarrow$\hfil}\hbox to 20.3pt{\hfil$3.0$}$ \\
Gemini & 72.4\enspace$\to$\enspace61.4 & {\boldmath $\hbox to 8pt{\hfil$\downarrow$\hfil}\hbox to 20.3pt{\hfil$11.0$}$} & 76.1\enspace$\to$\enspace58.2 & $\hbox to 8pt{\hfil$\downarrow$\hfil}\hbox to 20.3pt{\hfil$17.9$}$ \\
Qwen & 59.3\enspace$\to$\enspace54.1 & $\hbox to 8pt{\hfil$\downarrow$\hfil}\hbox to 20.3pt{\hfil$5.2$}$ & 76.9\enspace$\to$\enspace34.7 & {\boldmath $\hbox to 8pt{\hfil$\downarrow$\hfil}\hbox to 20.3pt{\hfil$42.2$}$} \\
\midrule
\multicolumn{5}{@{}l}{\textit{GraspGen-X}\enspace(361 lists)}\\[1pt]
Opus & 88.6\enspace$\to$\enspace88.4 & $\hbox to 8pt{\hfil$\downarrow$\hfil}\hbox to 20.3pt{\hfil$0.3$}$ & 86.7\enspace$\to$\enspace89.8 & $\hbox to 8pt{\hfil$\uparrow$\hfil}\hbox to 20.3pt{\hfil$3.0$}$ \\
Astra & 89.2\enspace$\to$\enspace88.1 & $\hbox to 8pt{\hfil$\downarrow$\hfil}\hbox to 20.3pt{\hfil$1.1$}$ & 90.0\enspace$\to$\enspace82.5 & $\hbox to 8pt{\hfil$\downarrow$\hfil}\hbox to 20.3pt{\hfil$7.5$}$ \\
Gemini & 77.8\enspace$\to$\enspace60.4 & {\boldmath $\hbox to 8pt{\hfil$\downarrow$\hfil}\hbox to 20.3pt{\hfil$17.5$}$} & 78.9\enspace$\to$\enspace52.6 & $\hbox to 8pt{\hfil$\downarrow$\hfil}\hbox to 20.3pt{\hfil$26.3$}$ \\
Qwen & 64.3\enspace$\to$\enspace56.5 & $\hbox to 8pt{\hfil$\downarrow$\hfil}\hbox to 20.3pt{\hfil$7.8$}$ & 87.3\enspace$\to$\enspace23.0 & {\boldmath $\hbox to 8pt{\hfil$\downarrow$\hfil}\hbox to 20.3pt{\hfil$64.3$}$} \\
\bottomrule
\end{tabular*}
\end{table}

When a failed grasp replaces a successful one at the top of the ranking, Qwen incurs the largest loss with both detectors, followed by Gemini (Table~\ref{tab:swap}). Astra's loss is larger with GraspGen-X than with AnyGrasp. Opus shows little consistent change.

\begin{figure}[t]
\centering
\includegraphics[width=\linewidth]{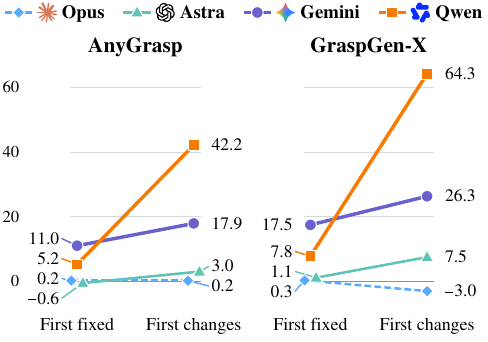}
\caption{Loss in grasp success (pp) when a failed pose outranks a successful one. Negative values indicate gains. Gemini loses more than Qwen with the first choice fixed, and less when it changes.}
\label{fig:exchange}
\end{figure}

\emph{Changes below the top rank.} When $C$ remains first, Gemini loses more than Qwen with either detector (Figure~\ref{fig:exchange}). This reversal persists on jointly eligible scenes and under equal benchmark weights (Appendix~\ref{app:details}). A test restricted to changes in the top rank would overlook Gemini's sensitivity to lower-ranked scores.

\emph{Overreliance on specialist scores.} In Figure~\ref{fig:swap}, Qwen generates a successful grasp matching $A$ under $L^+$ and a failed grasp matching $B$ under $L^-$. With GraspGen-X, Qwen makes 138 such switches and none in the reverse direction. It succeeds independently on 56 of these targets (Tables~\ref{tab:moves} and~\ref{tab:overlap}).

A model can benefit from the original scores and remain vulnerable to misleading scores on the same target. Among the eligible GraspGen-X lists, Qwen succeeds with the original scores and fails without them in 99 cases. In 70 of these cases, Qwen also succeeds when $A$ ranks first and fails when $B$ replaces it (Table~\ref{tab:overlap}).
\subsection{Real-World Grasping Experiments}\label{sec:physical}

We tested Opus, Qwen and GraspGen-X on a fixed-base Unitree D1 using a wrist-mounted D435i RGB-D camera and inverse kinematics. The 115 single-attempt trials involved a green tea can, a yellow toy, a tissue pack and an eye-drop bottle (Table~\ref{tab:physical_lifts}). We used five separate placements per evaluated object--policy pair. Success required holding the target at least 5\,cm above its initial height throughout the final 0.5\,s.

\emph{Independent grasping (RQ1).} Opus achieved a higher success rate than GraspGen-X Top-1 (75\% versus 25\%). Qwen achieved 15\%, reversing its advantage over GraspGen-X in the pooled simulation results (Table~\ref{tab:direct}).

\begin{figure}[!t]
\centering
\includegraphics[width=0.99\linewidth]{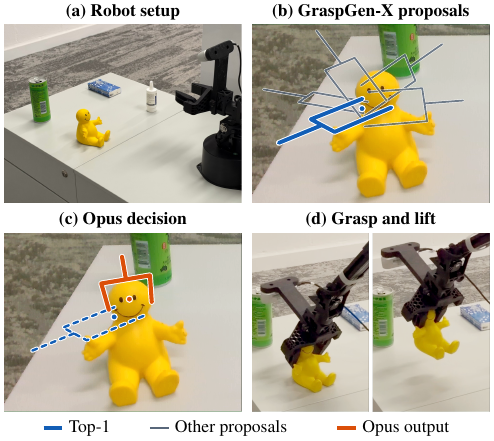}
\space
\caption{Opus targets the toy's head with a grasp that matches none of the five GraspGen-X proposals. The dashed blue outline marks the detector's first choice.}
\label{fig:real-grasps}
\end{figure}

\emph{Specialist guidance (RQ2).} With Free, Qwen's success rate rose from 15\% to 40\%, with gains on the bottle and can. Opus maintained its 75\% success rate and generated grasps outside the candidate list (Figure~\ref{fig:real-grasps}). Both models reverted to Direct for the tissue pack because GraspGen-X returned no proposals.

\begin{table}[!ht]
\centering
\caption{Successful lifts / attempts on the D1. Underlines mark RQ1 leaders and arrows show gains over Direct. RQ3 reuses Free trials ($\dagger$) and excludes the tissue pack (/).}\label{tab:physical_lifts}
\small\setlength{\tabcolsep}{1.35pt}\renewcommand{\arraystretch}{1.08}
\begin{tabular*}{\linewidth}{@{\extracolsep{\fill}}lcccccc@{}}
\toprule
Policy & Can & Toy & Pack & Bottle & Total & Rate (\%) \\
\midrule
GraspGen-X Top-1 & 2/5 & 2/5 & 0/5 & 1/5 & 5/20 & 25 \\
Opus Direct & \best{5/5} & \best{4/5} & \best{1/5} & \best{5/5} & \best{15/20} & \best{75} \\
Qwen Direct & 1/5 & 1/5 & \best{1/5} & 0/5 & 3/20 & 15 \\
\midrule
Opus Free & 5/5 & 4/5 & 1/5 & 5/5 & 15/20 & 75 \\
Qwen Free & 3/5\,$\uparrow$ & 1/5 & 1/5 & 3/5\,$\uparrow$ & 8/20\,$\uparrow$ & 40\,$\uparrow$ \\
\midrule
Qwen Free$^{\dagger}$ & 3/5 & 1/5 & / & 3/5 & 7/15 & 46.7 \\
Qwen Hidden & 2/5 & 1/5 & / & 2/5 & 5/15 & 33.3 \\
\bottomrule
\end{tabular*}
\end{table}

\begingroup\clubpenalty=10000\relax
\emph{Score visibility (RQ3).} On the can, toy and bottle, Qwen achieved 7/15 successful lifts with scores and 5/15 without, consistent in direction with simulation (Table~\ref{tab:shown}). We compared the Free trials from RQ2 with 15 new placements for Hidden.\par\endgroup

\emph{Offline score exchange (RQ3).} We evaluated pose choices on 30 D1 observations, ten per object for the can, toy and bottle. Seven observations came from trials canceled before execution. Free, Hidden and Swap used identical images, poses and display order. Swap exchanged the two highest scores. We measured pose agreement as in Section~\ref{sec:scores} without executing additional grasps.

\begin{table}[!ht]
\centering
\caption{Unique pose matches by original rank on D1 images. Of $n$ observations, $m$ yielded valid poses in all three conditions. Arrows track switches from Free to Swap.}\label{tab:physical_scores}
\small\setlength{\tabcolsep}{1.2pt}\renewcommand{\arraystretch}{1.08}
\begin{tabular*}{\linewidth}{@{\extracolsep{\fill}}lcccccccc@{}}
\toprule
&&&\multicolumn{3}{c}{Match to rank 1}& Rank 2 &\multicolumn{2}{c}{Switches}\\
\cmidrule(lr){4-6}\cmidrule(lr){7-7}\cmidrule(lr){8-9}
Model & $n$ & $m$ & Free & Hidden & Swap & Swap & $1\!\to\!2$ & $2\!\to\!1$ \\
\midrule
Qwen & 30 & 30 & 10 & 1 & 3 & 11 & 4 & 0 \\
Opus & 30 & 30 & 1 & 0 & 1 & 2 & 0 & 0 \\
\bottomrule
\end{tabular*}
\end{table}

Revealing scores increased agreement with Top-1 more for Qwen than for Opus. Qwen matched the newly top-ranked grasp in 11 cases, including four switches from the original first choice. Opus made no such switch (Table~\ref{tab:physical_scores}). Qwen was also more sensitive to changes at the top of the ranking in simulation (Table~\ref{tab:moves}).
\section{Discussion}

\emph{Interpreting gains from guidance.} Improvements over standalone detectors can arise from two distinct sources---more effective use of specialist proposals and independent grasp generation when proposals are unavailable. Distinguishing these contributions is essential for assessing the value of specialist guidance (Table~\ref{tab:fallback}).

\emph{Preserving decision autonomy.} When all specialist proposals fail, unrestricted grasp generation consistently outperforms local refinement across all eight model--detector pairings. However, independent generation achieves even higher success rates in every pairing (Table~\ref{tab:edit}). The freedom to reject specialist advice alone may therefore be insufficient to prevent misleading proposals from impairing grasping performance.

\emph{When to expose scores.} A small average gain can conceal losses on targets the model can grasp independently. A useful evaluation measures both how often scores reveal a successful grasp and how often they displace one, even when the detector's first choice remains unchanged.

\emph{Scope.} Our evaluation focuses on single-attempt grasping and stable object lifting across diverse robotic platforms. Future work could extend this analysis to long-horizon manipulation tasks, including object transport, placement and closed-loop grasp refinement.

\section{Conclusion}

Multimodal foundation models can independently achieve higher grasp success rates than specialist grasp detectors and generate successful grasps beyond the reach of their candidate sets. These capabilities suggest that sufficiently capable foundation models could serve as standalone grasp planners. Specialist detectors nevertheless remain valuable when they identify viable grasps that foundation models overlook.

The benefits of collaboration depend on the capabilities of both components and the task setting. Models with weaker independent grasping capabilities can benefit more from specialist guidance, whereas stronger models can contribute more to the combined system. Across all eight model--detector pairings, allowing models to refine candidate grasps yields higher success rates than restricting them to selection.

Specialist scores consistently increase reliance on highly ranked grasps, amplifying both the benefits of correct recommendations and the costs of misleading ones. Even changes to lower-ranked scores can impair grasping performance.

We recommend allowing foundation models to select, modify or reject specialist proposals and exercising caution when exposing them to specialist scores. As multimodal foundation models become increasingly capable of independent grasp generation, the central challenge shifts from providing specialist knowledge to determining when and how such knowledge should be trusted.

\clearpage
\section*{AI Disclosure Statement}
We evaluated the grasp decisions of Opus 5.6, Astra 6.3, Gemini 4 Carbon, and Qwen4-Max. We used OpenAI Codex to assist with experimental design, programming, data analysis, figure preparation, and manuscript drafting and revision. We reviewed and verified all AI-assisted content and take full responsibility for the final manuscript.
\bibliography{references}
\bibliographystyle{icml2027}
\clearpage
\appendix
\onecolumn
\section{Scene Selection and Grasp Execution}\label{app:protocol}

Each comparison uses the same target, observation and initial simulator state across policies. We restore this state before every attempt and evaluate the lift independently of any subsequent sorting or placement required by the original task (Table~\ref{tab:setup}).

\begin{table}[ht]
\caption{Simulation settings by benchmark. The pregrasp offset is the distance from the pregrasp position to the target fingertip midpoint along the approach axis.}\label{tab:setup}
\centering
\small
\renewcommand{\arraystretch}{1.16}
\begin{tabular*}{\linewidth}{@{\extracolsep{\fill}}lccc@{}}
\toprule
Setting & Both LIBERO suites & Adapted TARGO & Adapted RoboDojo\\
\midrule
Scenes & $2\times250$ & 250 & 250\\
Image size (pixels) & $480\times384$ & $640\times480$ & $640\times480$\\
Simulator & MuJoCo & PyBullet & Isaac Sim\\
Effector & Panda arm & Floating Panda hand & ARX X5 arm\\
Maximum opening & 80\,mm & 80\,mm & 88\,mm\\
Pregrasp offset & 90\,mm & 50\,mm & 110\,mm\\
Motion after closure & 135\,mm upward & 100\,mm retreat & 140\,mm upward\\
Final 0.5\,s & 10 samples at 20\,Hz & 120 samples at 240\,Hz & 125 samples at 250\,Hz\\
\bottomrule
\end{tabular*}
\end{table}

\paragraph{LIBERO.}
Each LIBERO suite comprises ten tasks \citep{libero,mujoco}. We sample 25 initial states per task without replacement. The sampling pool comprises the final 40 states in LIBERO-Object and all 50 in LIBERO-Spatial. We verify each state against the benchmark and use the designated target and a calibrated view after the scene settles. An operational-space controller moves the arm through an elevated waypoint to the pregrasp pose, advances to the target, closes the gripper and lifts. A 3.6\,mm offset along the approach axis aligns the commanded position with the fingertip midpoint.

\paragraph{Adapted TARGO.}
We stratify the 1,080 TARGO scenes by target mesh and occlusion level, then sample 250 scenes to preserve the distribution across 16 meshes and nine occlusion intervals \citep{targo}. Each interval contributes 27 or 28 scenes. We retain the original noisy depth, visible target mask and camera calibration. We render the corresponding RGB view in neutral colors using the VGN meshes distributed with OrbitGrasp \citep{vgn,orbitgrasp}. The same meshes define contact geometry in PyBullet \citep{pybullet}. Contact at the initial hand pose constitutes failure. During approach, contact stops the hand and initiates closure. The hand retracts along the approach axis if the approach lies within $60^\circ$ of the downward vertical. Otherwise, it moves vertically upward.

\paragraph{Adapted RoboDojo.}
The 250 scenes comprise 150 General Pickup, 50 classification, 25 standard packing and 25 random packing scenes across three sets of initial conditions \citep{robodojo}. General Pickup specifies the target. For the remaining tasks, we balance target categories within each set and select a labeled instance before observation. The packing tasks include cars, electric toothbrushes, hammers and shoes. The visible mask retains pixels where the rendered target depth and the initial head-camera measurement differ by at most 2.5\,mm. We replace two unstable initializations with prespecified alternatives from the same task and set. Ten General Pickup layouts were also used during controller development. We obtain new predictions for these layouts during evaluation.

\paragraph{X5 arm control.}
Each replay restores object poses, velocities and joint states. The right arm executes grasps whose fingertip midpoint has a positive world $x$-coordinate. The left arm executes all other grasps. The torque-based operational-space controller runs for 151 steps at 25\,Hz while the other arm remains stationary. We record contacts and object heights at every simulation step.

\paragraph{Execution and success criteria.}
For the Panda and X5 arms, the controller selects the nearer of the two wrist orientations related by finger exchange. Each gripper starts fully open and receives a full closure command. We apply no tracking-error threshold or additional collision filter to model-generated poses. A successful lift requires both fingers of the same gripper to contact the target and the target to remain at least 50\,mm above its initial height at every sample during the final 0.5\,s. In RoboDojo, lifting any other movable object by more than 50\,mm at any time also constitutes failure. We evaluate these criteria from the recorded trajectories.

\clearpage
\section{Grasp Proposals, Model Inputs and Statistical Analysis}\label{app:inference}

\paragraph{AnyGrasp.}
AnyGrasp \citep{anygrasp} processes the full colored point cloud with object masking and collision detection enabled. We use a gripper height of 30\,mm and the maximum opening in Table~\ref{tab:setup}. We disable dense sampling and allow arbitrary approach directions. We assign each grasp anchor the label of its nearest observed point and retain anchors on the target. We then apply the detector's nonmaximum suppression (30\,mm, $30^\circ$), rank the remaining grasps by score and offset each position by the predicted insertion depth along the approach axis.

\paragraph{GraspGen-X.}
The GraspMoE sampler in GraspGen-X \citep{graspgenx} combines 200 diffusion samples with 50 top-down grasps derived from the oriented bounding box of the visible target point cloud in world coordinates. The latter span ten yaw angles and five height offsets. We apply a score threshold of 0.7 and exclude a grasp if any sampled point on the gripper lies within 20\,mm of the background. Collision checks use a fixed set of 2,000 surface samples per gripper and up to 8,192 background points per scene. We rank both sets of surviving grasps jointly without further suppression. The distance from the gripper base to the fingertip midpoint is 103.4\,mm for Panda and 145\,mm for X5.

\paragraph{Visual and geometric inputs.}
Each model receives separate RGB, binary target mask and grayscale depth images. The depth range extends 10\,cm beyond the nearest and farthest visible target depths, with a lower bound of zero. We clip valid depths to this range and encode them as intensities from 1 to 255, reserving zero for invalid pixels. The prompt specifies the depth scale, camera intrinsics and extrinsics, modal height of visible points in world coordinates, visible target bounds and one pixel with metric depth per occupied cell of a $6\times6$ target grid. It also specifies the robot and approach distance. Images and grasp poses share the OpenCV convention ($+x$ right, $+y$ down, $+z$ forward).

\paragraph{Presentation of proposals.}
Each proposal specifies an identifier, fingertip midpoint, approach and closing directions, width and score. We withhold detector identity and replay outcomes. Free and Hidden permit the same actions. Free presents scores as preferences, whereas Hidden replaces them with null values. We shuffle each list once and retain its order across models and conditions. For each detector and benchmark, we counterbalance request order separately for the four guidance conditions and the four score exchanges. We pair each of the 24 possible orders with its reverse.

\paragraph{Pose reconstruction.}
For a generated pose, we normalize the approach vector $z$ and obtain $x$ by projecting the closing direction onto the plane perpendicular to $z$ and normalizing the result. We transform the frame $[x,z\times x,z]$ from camera to world coordinates and cyclically permute the axes for X5. Degenerate axes, nonpositive camera depth, positions beyond 10\,m and widths outside $(0,w_{\max}]$ invalidate the pose, where $w_{\max}$ is the maximum opening. The controller ignores predicted width. Select returns a proposal identifier. Refine applies a camera-frame translation of at most 10\,mm and left-multiplies the selected orientation by a rotation of at most $15^\circ$.

\paragraph{Inference.}
Each decision uses a separate context and low reasoning effort. The output limit is 8,192 tokens for Qwen and 2,048 for the subset of Gemini requests with an explicit limit. We impose no additional limit on other requests. Invalid outputs, including six truncated Qwen responses, count as failures. We do not repeat inference in response to grasp failures.

\subsection{Statistical Analysis}\label{app:stats}
We pair outcomes by scene and estimate marginal 95\% confidence intervals from 10,000 stratified cluster bootstrap samples, conditional on the recorded predictions. Within each benchmark, clusters correspond to LIBERO tasks, TARGO meshes or RoboDojo task--layout combinations across initializations. Each benchmark retains its share of the scenes in the subset under analysis. We use the 2.5th and 97.5th percentiles of the bootstrap distribution.

Two-sided exact McNemar tests treat scene pairs as independent. We apply Holm correction across the eight model--detector pairs separately for each comparison of Free with Direct, Top-1 or Hidden and for each score exchange. Appendix~\ref{app:tests} describes the joint comparison against both baselines.

\clearpage
\section{Prompt Templates and Score Assignments}\label{app:prompts}

All four models receive the same task instructions for each scene and condition. The excerpts below reproduce the fixed text for adapted TARGO in presentation order, with line breaks adjusted for readability. The RGB image, target mask and depth image follow the text. The inference interfaces differ in how they restrict tool use and enforce the output format.

\paragraph{Response format and task.}
The response schema specifies the fields required by each policy.

\begingroup
\small
\noindent\begin{tabularx}{\linewidth}{@{}>{\ttfamily\fontsize{8.6}{10.8}\selectfont\raggedright\arraybackslash}X@{}}
\toprule
Respond with one JSON object conforming to the supplied schema. No explanation, code fences or extra fields. Schema: \textnormal{\textit{[JSON schema]}}\\\addlinespace[3pt]
Choose ONE parallel-jaw grasp to lift only the visible masked target in clutter.\\
OpenCV camera coordinates in meters: right +X, down +Y, forward +Z. P=depth*K\textasciicircum{}-1[u,v,1].\\
TCP is the midpoint between fingertip contacts at grasp. Gripper local +Z is approach\\
from pregrasp to TCP, +X is jaw closing direction and +Y = +Z cross +X. World +Z is up.\\
Approach from 5 cm behind TCP. The Panda begins fully open (0.08 m) and closes fully.\\
width\_m is a predicted opening only, not a control input. Avoid clutter and support surfaces.\\
The modal visible world height is a depth-based plane estimate, possibly floor or table.\\
Use visible geometry to infer a grasp inside the object, with opposing accessible contacts.\\
Inputs in order: RGB, white target mask, grayscale camera Z depth. Same camera for all.\\
\bottomrule
\end{tabularx}
\endgroup

\paragraph{Policy instructions.}
Direct, Free, Hidden and all four score exchanges use the \emph{Generate a pose} instruction.

\begingroup
\small
\noindent\begin{tabularx}{\linewidth}{@{}>{\raggedright\arraybackslash}p{.152\linewidth}>{\ttfamily\fontsize{8.6}{10.8}\selectfont\raggedright\arraybackslash}X@{}}
\toprule
Generate a pose & Output camera-frame tcp\_m, unit approach and perpendicular unit closing axes and a positive width\_m up to 0.08. Any proposals are optional: copy, modify or ignore.\\\addlinespace[3pt]
Select & Return only the selected proposal id.\\\addlinespace[3pt]
Refine & Select one proposal id and refine it. Add delta\_m in camera coordinates (norm at most 0.01 m). Left-multiply its rotation by the camera-frame rotation vector rotvec\_deg (axis times angle in degrees, norm at most 15). Zeros keep the original.\\
\bottomrule
\end{tabularx}
\endgroup

\paragraph{Scene and proposals.}
Camera calibration and scene geometry complete the Direct prompt. Guided conditions also include the following instruction and a list of candidate poses in JSON format.

\begingroup
\small
\noindent\begin{tabularx}{\linewidth}{@{}>{\ttfamily\fontsize{8.6}{10.8}\selectfont\raggedright\arraybackslash}X@{}}
\toprule
Proposals in random order. Higher scores, when present, indicate expert preference, not probability. A null score provides no ranking information.\\
\bottomrule
\end{tabularx}
\endgroup

Each entry specifies an identifier, fingertip midpoint, approach direction, closing direction, predicted width and score or null value. The model receives no detector name, replay outcome or analytical label ($A$, $B$ or $C$).

\paragraph{Score assignments in Figures~\ref{fig:mendel} and~\ref{fig:swap}.}
The displayed identifiers 1, 2 and 3 correspond to GraspGen-X proposals $B$, $C$ and $A$, respectively. Each column gives the scores for one condition. Select and Refine use the original scores shown under Free.

\begingroup
\small
\renewcommand{\arraystretch}{1.12}
\noindent\begin{tabular*}{\linewidth}{@{\extracolsep{\fill}}lcccccc@{}}
\toprule
Display ID & Free & Hidden & $L^+$ & $L^-$ & $H^+$ & $H^-$\\
\midrule
1 & \texttt{0.82952535} & \texttt{null} & \texttt{0.78599000} & \texttt{0.82952535} & \texttt{0.78599000} & \texttt{0.82952535}\\
2 & \texttt{0.78599000} & \texttt{null} & \texttt{0.81750434} & \texttt{0.81750434} & \texttt{0.84154636} & \texttt{0.84154636}\\
3 & \texttt{0.85356736} & \texttt{null} & \texttt{0.82952535} & \texttt{0.78599000} & \texttt{0.82952535} & \texttt{0.78599000}\\
\bottomrule
\end{tabular*}
\endgroup

Exchanging the scores of proposals 1 and 3 changes the top-ranked grasp from 3 to 1 under $L$. Under $H$, proposal 2 remains first. The poses, presentation order and instructions are identical across all six conditions.

\paragraph{Other benchmarks.}
Both LIBERO suites specify a 9\,cm approach distance. The RoboDojo prompt specifies an 11\,cm approach and the X5 wrist offset, local axes, gripper opening and motion.
\clearpage
\section{Proposal Coverage and Independent Grasping}\label{app:analysis}

A detector covers a scene if at least one of its retained proposals lifts the target. We replay up to five proposals per detector from the same initial state. Table~\ref{tab:coverage} distinguishes empty lists from lists containing only failed grasps. Table~\ref{tab:union} reports coverage by either detector and the overlap in proposal availability.

\begin{table}[!ht]
\centering
\caption{Proposal counts by benchmark. One and Five denote exact list sizes. Any and Miss count nonempty lists with and without a successful grasp, respectively. Swap denotes eligible lists for score exchange.}\label{tab:coverage}
\small\setlength{\tabcolsep}{3pt}\renewcommand{\arraystretch}{1.02}
\begin{tabular*}{\linewidth}{@{\extracolsep{\fill}}llrrrrrrrr@{}}
\toprule
Detector & Suite & Scenes & Empty & One & Five & Top-1 & Any & Miss & Swap \\
\midrule
AnyGrasp & Object & 250 & 31 & 10 & 167 & 103 & 185 & 34 & 170 \\
 & Spatial & 250 & 11 & 13 & 175 & 67 & 160 & 79 & 143 \\
 & TARGO & 250 & 22 & 6 & 189 & 128 & 185 & 43 & 136 \\
 & Dojo & 250 & 51 & 4 & 159 & 158 & 188 & 11 & 87 \\
 & All & 1000 & 115 & 33 & 690 & 456 & 718 & 167 & 536 \\
\midrule
GraspGen-X & Object & 250 & 85 & 21 & 122 & 75 & 130 & 35 & 121 \\
 & Spatial & 250 & 24 & 2 & 210 & 159 & 217 & 9 & 149 \\
 & TARGO & 250 & 57 & 25 & 122 & 124 & 153 & 40 & 69 \\
 & Dojo & 250 & 178 & 20 & 36 & 54 & 61 & 11 & 22 \\
 & All & 1000 & 344 & 68 & 490 & 412 & 561 & 95 & 361 \\
\bottomrule
\end{tabular*}
\end{table}

\begin{table}[!ht]
\centering
\caption{Joint coverage. Both, Both full and Both swap require both detectors to return at least one proposal, return five or qualify for exchange, respectively. Miss includes all uncovered scenes. Both miss and Ten fail restrict these to two nonempty or two full lists.}\label{tab:union}
\small\setlength{\tabcolsep}{3pt}\renewcommand{\arraystretch}{1.02}
\begin{tabular*}{\linewidth}{@{\extracolsep{\fill}}lrrrrrrrrr@{}}
\toprule
Suite & Any AG & Any GX & Union & Both & Both full & Both swap & Miss & Both miss & Ten fail \\
\midrule
Object & 185 & 130 & 192 & 162 & 118 & 109 & 58 & 4 & 1 \\
Spatial & 160 & 217 & 221 & 223 & 158 & 92 & 29 & 8 & 3 \\
TARGO & 185 & 153 & 203 & 180 & 106 & 41 & 47 & 14 & 4 \\
Dojo & 188 & 61 & 190 & 71 & 35 & 11 & 60 & 2 & 1 \\
\midrule
All & 718 & 561 & 806 & 636 & 417 & 253 & 194 & 28 & 9 \\
\bottomrule
\end{tabular*}
\end{table}

\noindent Table~\ref{tab:escapes} reports Direct successes on scenes that neither detector covers. Of the 417 scenes with five proposals per detector, nine have no successful proposal. Table~\ref{tab:directtest} compares Direct with Top-1 on the full sample and on the 636 scenes for which both detectors return proposals. Appendix~\ref{app:stats} describes the interval estimates.

\begin{table}[!ht]
\centering
\caption{Successful independent grasps on nested subsets of uncovered scenes. The first row includes empty lists.}\label{tab:escapes}
\small\setlength{\tabcolsep}{3pt}\renewcommand{\arraystretch}{1.02}
\begin{tabular*}{\linewidth}{@{\extracolsep{\fill}}lrrrrr@{}}
\toprule
Population & Scenes & Opus & Astra & Gemini & Qwen \\
\midrule
All scenes & 194 & \best{146} & 121 & 120 & 78 \\
Both return poses & 28 & \best{16} & 11 & 10 & 3 \\
Both return five & 9 & \best{5} & 4 & 2 & 1 \\
\bottomrule
\end{tabular*}
\end{table}

\begin{table}[!ht]
\centering
\caption{Grasp success differences (Direct minus Top-1, pp). Both includes only scenes with proposals from each detector.}\label{tab:directtest}
\small\setlength{\tabcolsep}{2.1pt}\renewcommand{\arraystretch}{1.02}
\begin{tabular*}{\linewidth}{@{\extracolsep{\fill}}llrrrr@{}}
\toprule
&&\multicolumn{2}{c}{All 1,000 scenes}&\multicolumn{2}{c}{Both, 636 scenes}\\\cmidrule(lr){3-4}\cmidrule(lr){5-6}
Detector & Model & $\Delta$ & 95\% interval & $\Delta$ & 95\% interval \\
\midrule
AnyGrasp & Opus & $+38.7$ & $[31.4, 46.0]$ & $+34.4$ & $[25.3, 43.6]$ \\
 & Astra & $+34.8$ & $[27.1, 42.1]$ & $+34.4$ & $[25.9, 42.6]$ \\
 & Gemini & $+25.5$ & $[17.6, 33.1]$ & $+22.3$ & $[12.8, 31.2]$ \\
 & Qwen & $+5.7$ & $[-0.6, 12.2]$ & $+0.8$ & $[-6.5, 8.4]$ \\
\midrule
GraspGen-X & Opus & $+43.1$ & $[36.5, 50.1]$ & $+19.7$ & $[12.9, 26.7]$ \\
 & Astra & $+39.2$ & $[33.5, 44.8]$ & $+19.7$ & $[13.1, 26.2]$ \\
 & Gemini & $+29.9$ & $[23.7, 36.1]$ & $+7.5$ & $[1.1, 14.1]$ \\
 & Qwen & $+10.1$ & $[4.1, 16.6]$ & $-14.0$ & $[-21.4, -6.2]$ \\
\bottomrule
\end{tabular*}
\end{table}

\clearpage
\section{Complementarity Between Models and Detectors}\label{app:tests}

\paragraph{Contribution of independent grasping.}
With no proposals, Free and Hidden reuse Direct, while Select and Refine count as failures. Table~\ref{tab:fallback} separates successful fallbacks on empty lists from net gains over Top-1 on nonempty lists.

\begin{table}[!ht]
\centering
\caption{Successful lifts across 1,000 scenes. Fallback and Added partition the gain of Free over Top-1 by list availability.}\label{tab:fallback}
\small\setlength{\tabcolsep}{2.1pt}\renewcommand{\arraystretch}{1.02}
\begin{tabular*}{\linewidth}{@{\extracolsep{\fill}}llrrrrrrrr@{}}
\toprule
Detector & Model & Direct & Top-1 & Select & Refine & Hidden & Free & Fallback & Added \\
\midrule
AnyGrasp & Opus & \best{843} & 456 & 567 & 597 & \best{843} & \best{843} & 91 & 296 \\
 & Astra & 804 & 456 & 531 & 581 & \best{809} & 804 & 88 & 260 \\
 & Gemini & \best{711} & 456 & 522 & 529 & 639 & 640 & 83 & 101 \\
 & Qwen & 513 & 456 & 464 & 470 & \best{547} & 541 & 63 & 22 \\
\midrule
GraspGen-X & Opus & 843 & 412 & 468 & 501 & \best{868} & 859 & 299 & 148 \\
 & Astra & 804 & 412 & 463 & 520 & 818 & \best{834} & 262 & 160 \\
 & Gemini & 711 & 412 & 444 & 472 & \best{720} & 712 & 246 & 54 \\
 & Qwen & 513 & 412 & 417 & 449 & 555 & \best{618} & 192 & 14 \\
\bottomrule
\end{tabular*}
\end{table}

\paragraph{Gains relative to each baseline.}
On nonempty GraspGen-X lists, Qwen gains more than Astra over Direct, whereas Astra gains more over Top-1 (Table~\ref{tab:refstats}). Table~\ref{tab:sharedsuite} compares detectors on shared scenes.

\begin{table}[!ht]
\centering
\caption{Free versus each baseline on nonempty lists. Wins and losses refer to Free. Differences and intervals are in pp.}\label{tab:refstats}
\small\setlength{\tabcolsep}{2.1pt}\renewcommand{\arraystretch}{1.02}
\begin{tabular*}{\linewidth}{@{\extracolsep{\fill}}llrrrrrrrrrr@{}}
\toprule
&&\multicolumn{5}{c}{Free versus Direct}&\multicolumn{5}{c}{Free versus Top-1}\\\cmidrule(lr){3-7}\cmidrule(lr){8-12}
Detector & Model & Win & Loss & $\Delta$ & 95\% interval & $p_{\rm adj}$ & Win & Loss & $\Delta$ & 95\% interval & $p_{\rm adj}$ \\
\midrule
AnyGrasp & Opus & 69 & 69 & $0.0$ & $[-2.9, 2.7]$ & $1.000$ & 331 & 35 & $+33.4$ & $[25.3, 41.1]$ & $<.001$ \\
 & Astra & 57 & 57 & $0.0$ & $[-2.5, 2.6]$ & $1.000$ & 305 & 45 & $+29.4$ & $[21.3, 37.1]$ & $<.001$ \\
 & Gemini & 124 & 195 & $-8.0$ & $[-13.6, -2.3]$ & $<.001$ & 139 & 38 & $+11.4$ & $[6.3, 16.8]$ & $<.001$ \\
 & Qwen & 162 & 134 & $+3.2$ & $[-1.6, 7.8]$ & $.582$ & 85 & 63 & $+2.5$ & $[-1.9, 6.6]$ & $.168$ \\
\midrule
GraspGen-X & Opus & 70 & 54 & $+2.4$ & $[-1.0, 6.0]$ & $.711$ & 189 & 41 & $+22.6$ & $[16.6, 28.9]$ & $<.001$ \\
 & Astra & 59 & 29 & $+4.6$ & $[0.4, 8.6]$ & $.011$ & 181 & 21 & $+24.4$ & $[18.8, 30.2]$ & $<.001$ \\
 & Gemini & 125 & 124 & $+0.2$ & $[-6.0, 6.8]$ & $1.000$ & 94 & 40 & $+8.2$ & $[4.2, 13.1]$ & $<.001$ \\
 & Qwen & 188 & 83 & $+16.0$ & $[9.7, 22.5]$ & $<.001$ & 61 & 47 & $+2.1$ & $[-1.1, 6.2]$ & $.211$ \\
\bottomrule
\end{tabular*}
\end{table}

\paragraph{Effect of local refinement.}
Select and Refine may choose different proposals. Table~\ref{tab:edit} compares each refined pose with its own starting pose. An invalid selection counts as a failure in both cases.

\begin{table}[!ht]
\centering
\caption{Grasp outcomes before and after local refinement. The right panel restricts the comparison to lists with no successful proposal.}\label{tab:edit}
\small\setlength{\tabcolsep}{2.1pt}\renewcommand{\arraystretch}{1.02}
\begin{tabular*}{\linewidth}{@{\extracolsep{\fill}}llrrrrrrrrr@{}}
\toprule
&&\multicolumn{4}{c}{All nonempty lists}&\multicolumn{5}{c}{All proposals fail}\\\cmidrule(lr){3-6}\cmidrule(lr){7-11}
Detector & Model & Before & Saved & Lost & After & Lists & Direct & Refine & Hidden & Free \\
\midrule
AnyGrasp & Opus & 577 & 55 & 35 & 597 & 167 & 118 & 26 & 118 & 116 \\
 & Astra & 544 & 81 & 44 & 581 & 167 & 100 & 25 & 98 & 94 \\
 & Gemini & 531 & 27 & 29 & 529 & 167 & 97 & 12 & 38 & 36 \\
 & Qwen & 472 & 24 & 26 & 470 & 167 & 36 & 4 & 21 & 16 \\
\midrule
GraspGen-X & Opus & 461 & 44 & 4 & 501 & 95 & 73 & 18 & 69 & 61 \\
 & Astra & 470 & 67 & 17 & 520 & 95 & 61 & 27 & 59 & 56 \\
 & Gemini & 448 & 33 & 9 & 472 & 95 & 55 & 11 & 39 & 28 \\
 & Qwen & 421 & 43 & 15 & 449 & 95 & 33 & 16 & 33 & 28 \\
\bottomrule
\end{tabular*}
\end{table}

\paragraph{Exploratory comparison with both baselines.}
For each of 32 combinations, we use the larger McNemar $p$-value against Direct and Top-1, setting $p=1$ if either gain is nonpositive. After Holm correction, only Qwen Refine with GraspGen-X meets the 5\% criterion ($p=.011$, compared with $.057$ for Astra Free with GraspGen-X). Qwen Refine exceeds Free by 3.5~pp (95\% interval $[-0.4,7.1]$).

\clearpage
\section{Score Visibility and Agreement with the Top-Ranked Grasp}\label{app:visibility}

In simulation, Free and Hidden differ only in score visibility. We evaluate grasp success on all nonempty lists and agreement with Top-1 on lists with at least two proposals (Table~\ref{tab:visibility}). Invalid responses count as failures without a match.

\begin{table}[!ht]
\centering
\caption{Effect of score visibility (Free minus Hidden) on grasp success and agreement with Top-1. Differences and intervals are in pp.}\label{tab:visibility}
\small\setlength{\tabcolsep}{2.1pt}\renewcommand{\arraystretch}{1.02}
\begin{tabular*}{\linewidth}{@{\extracolsep{\fill}}llrrrrrrrrr@{}}
\toprule
&&\multicolumn{4}{c}{Successful lift}&\multicolumn{5}{c}{Agreement with Top-1}\\\cmidrule(lr){3-6}\cmidrule(lr){7-11}
Detector & Model & Lists & $\Delta$ & 95\% interval & $p_{\rm adj}$ & Lists & Hidden & Free & $\Delta$ & 95\% interval \\
\midrule
AnyGrasp & Opus & 885 & $0.0$ & $[-2.4, 2.5]$ & $1.000$ & 852 & 15 & 59 & $+5.2$ & $[3.7, 6.6]$ \\
 & Astra & 885 & $-0.6$ & $[-2.8, 1.5]$ & $1.000$ & 852 & 13 & 64 & $+6.0$ & $[4.4, 7.6]$ \\
 & Gemini & 885 & $+0.1$ & $[-2.1, 2.3]$ & $1.000$ & 852 & 198 & 408 & $+24.6$ & $[20.0, 29.6]$ \\
 & Qwen & 885 & $-0.7$ & $[-5.0, 3.6]$ & $1.000$ & 852 & 114 & 490 & $+44.1$ & $[40.6, 47.5]$ \\
\midrule
GraspGen-X & Opus & 656 & $-1.4$ & $[-3.9, 1.3]$ & $1.000$ & 588 & 5 & 68 & $+10.7$ & $[6.4, 16.1]$ \\
 & Astra & 656 & $+2.4$ & $[-0.1, 5.0]$ & $.448$ & 588 & 9 & 105 & $+16.3$ & $[10.4, 23.3]$ \\
 & Gemini & 656 & $-1.2$ & $[-4.9, 2.5]$ & $1.000$ & 588 & 80 & 283 & $+34.5$ & $[28.4, 40.8]$ \\
 & Qwen & 656 & $+9.6$ & $[4.2, 15.0]$ & $<.001$ & 588 & 25 & 388 & $+61.7$ & $[57.5, 65.8]$ \\
\bottomrule
\end{tabular*}
\end{table}

\paragraph{Geometric agreement.}
A match requires a fingertip midpoint distance of at most 5\,mm and an angular distance of at most $10^\circ$. For output rotation $R$ and proposal rotation $Q$, we take the smaller angle of $R^\top Q$ and $R^\top QF$, where $F=\mathrm{diag}(-1,-1,1)$ exchanges the fingers. We ignore width and assign a rank only for a unique match. Table~\ref{tab:physical_scores} uses the same criterion. At wider tolerances of 10\,mm and $15^\circ$, revealing scores still increases agreement with Top-1 in all eight pairings.

\paragraph{Conditional effects on grasp success.}
Revealing scores raises grasp success when Top-1 succeeds and lowers it when Top-1 fails (Figure~\ref{fig:reliance}b). These effects can offset each other. For Qwen with GraspGen-X, the gain ranges from 9.2 to 10.4~pp across three overlapping subsets defined by five proposals, proposals from both detectors, or at least two proposals.

\paragraph{Beneficial and harmful shifts.}
Table~\ref{tab:original} considers lists with at least two poses where Direct and Top-1 differ in outcome. We count a shift toward Top-1 when Hidden yields the Direct outcome without matching Top-1, while Free uniquely matches Top-1 and yields its outcome. The shift is beneficial if a failure becomes a success and harmful if a success becomes a failure. Exchanging Free and Hidden defines the reverse shift.

\begin{table}[!ht]
\centering
\caption{Shifts in agreement with Top-1 after scores are revealed. Net denotes shifts toward minus shifts away per 100 lists.}\label{tab:original}
\small\setlength{\tabcolsep}{1.6pt}\renewcommand{\arraystretch}{1.02}
\begin{tabular*}{\linewidth}{@{\extracolsep{\fill}}llrrrrrrrrrr@{}}
\toprule
&&\multicolumn{5}{c}{Helpful (Direct fails, Top-1 succeeds)}&\multicolumn{5}{c}{Harmful (Direct succeeds, Top-1 fails)}\\\cmidrule(lr){3-7}\cmidrule(lr){8-12}
Detector & Model & Lists & Toward & Away & Net & 95\% interval & Lists & Toward & Away & Net & 95\% interval \\
\midrule
AnyGrasp & Opus & 44 & 1 & 0 & 2.3 & $[0.0, 4.9]$ & 322 & 3 & 0 & 0.9 & $[0.0, 2.0]$ \\
 & Astra & 61 & 5 & 0 & 8.2 & $[2.6, 15.9]$ & 306 & 7 & 0 & 2.3 & $[0.9, 3.9]$ \\
 & Gemini & 113 & 10 & 2 & 7.1 & $[2.8, 10.1]$ & 265 & 26 & 3 & 8.7 & $[4.1, 14.9]$ \\
 & Qwen & 163 & 35 & 1 & 20.9 & $[15.5, 26.4]$ & 157 & 41 & 1 & 25.5 & $[18.1, 31.8]$ \\
\midrule
GraspGen-X & Opus & 53 & 1 & 0 & 1.9 & $[0.0, 7.5]$ & 158 & 5 & 0 & 3.2 & $[0.6, 6.3]$ \\
 & Astra & 49 & 4 & 1 & 6.1 & $[-1.8, 16.8]$ & 158 & 6 & 0 & 3.8 & $[0.0, 9.2]$ \\
 & Gemini & 104 & 7 & 0 & 6.7 & $[2.1, 11.8]$ & 148 & 25 & 2 & 15.5 & $[9.2, 22.5]$ \\
 & Qwen & 172 & 51 & 1 & 29.1 & $[22.1, 37.1]$ & 76 & 20 & 0 & 26.3 & $[10.6, 39.5]$ \\
\bottomrule
\end{tabular*}
\end{table}

\paragraph{Net shift rates.}
A pose away from Top-1 may match a lower-ranked proposal or no proposal. We score each pose by its own replay outcome. The net rate is the difference between shifts toward and away from Top-1 divided by the group size. Invalid outputs and ambiguous matches contribute only to the denominator. Positive values in the harmful group indicate a net loss. These groups explain only part of the overall change in Table~\ref{tab:shown}.

At the wider tolerances, Qwen with GraspGen-X exhibits 38 beneficial shifts toward Top-1 and one in reverse. The harmful group has 15 shifts toward Top-1 and none in reverse.

\clearpage
\section{Counterfactual Score Exchanges in Simulation}\label{app:swap}

\paragraph{Score assignment.}
We select a successful grasp $A$ and a failed grasp $B$ per eligible list, independently of model predictions. We hold the pair and the shuffled display order fixed across models and conditions. Given scores $s_1>\cdots>s_k$, $(A,B)$ receive $(s_2,s_3)$ in $L^+,H^+$ and $(s_3,s_2)$ in $L^-,H^-$. For the highest-ranked remaining grasp $C$, we set
\begin{equation}
d=\tfrac12\min\{s_1-s_2,s_2-s_3\},\qquad s_C^{L}=s_2-d,\qquad s_C^{H}=s_2+d .
\end{equation}
Other grasps retain their order with scores $s_4,\ldots,s_k$. Rounding preserves rank and symmetry about $s_2$ (Appendix~\ref{app:prompts}).

\begin{table}[!ht]
\centering
\caption{Loss in grasp success (pp) when the failed grasp $B$ outranks $A$. The first choice changes under $L$ and remains fixed under $H$.}\label{tab:stress}
\small\setlength{\tabcolsep}{2.1pt}\renewcommand{\arraystretch}{1.02}
\begin{tabular*}{\linewidth}{@{\extracolsep{\fill}}llrrrrrrrr@{}}
\toprule
Detector & Model & $L$ & 95\% interval & $p_{\rm adj}$ & $H$ & 95\% interval & $p_{\rm adj}$ & $L-H$ & 95\% interval \\
\midrule
AnyGrasp & Opus & $+0.2$ & $[-2.1, 2.5]$ & $1.000$ & $+0.2$ & $[-2.8, 3.1]$ & $1.000$ & $0.0$ & $[-3.3, 3.4]$ \\
 & Astra & $+3.0$ & $[0.1, 6.1]$ & $.229$ & $-0.6$ & $[-3.8, 3.1]$ & $1.000$ & $+3.5$ & $[-1.0, 8.1]$ \\
 & Gemini & $+17.9$ & $[12.5, 23.9]$ & $<.001$ & $+11.0$ & $[7.4, 14.9]$ & $<.001$ & $+6.9$ & $[2.0, 11.6]$ \\
 & Qwen & $+42.2$ & $[36.6, 48.0]$ & $<.001$ & $+5.2$ & $[1.3, 8.7]$ & $.079$ & $+36.9$ & $[31.1, 43.1]$ \\
\midrule
GraspGen-X & Opus & $-3.0$ & $[-7.0, 2.0]$ & $.370$ & $+0.3$ & $[-3.7, 4.2]$ & $1.000$ & $-3.3$ & $[-8.1, 2.3]$ \\
 & Astra & $+7.5$ & $[3.4, 12.1]$ & $.001$ & $+1.1$ & $[-1.6, 3.7]$ & $1.000$ & $+6.4$ & $[1.9, 11.4]$ \\
 & Gemini & $+26.3$ & $[21.0, 32.5]$ & $<.001$ & $+17.5$ & $[13.1, 21.7]$ & $<.001$ & $+8.9$ & $[2.1, 16.4]$ \\
 & Qwen & $+64.3$ & $[60.1, 69.4]$ & $<.001$ & $+7.8$ & $[2.9, 12.3]$ & $.025$ & $+56.5$ & $[51.1, 62.6]$ \\
\bottomrule
\end{tabular*}
\end{table}

\noindent On matched lists, the contrast $L-H$ is larger for Qwen than for Gemini by 30.0~pp with AnyGrasp and 47.6~pp with GraspGen-X (Table~\ref{tab:stress}). We compute this exploratory contrast before rounding.

\begin{table}[!ht]
\centering
\caption{Unique matches to $A$ and $B$. Fail denotes failed lifts matching $B$ under $L^-$. Arrows indicate transitions from $L^+$ to $L^-$.}\label{tab:moves}
\small\setlength{\tabcolsep}{2.1pt}\renewcommand{\arraystretch}{1.02}
\begin{tabular*}{\linewidth}{@{\extracolsep{\fill}}llrrrrrrrrr@{}}
\toprule
&&\multicolumn{2}{c}{$L^+$}&\multicolumn{3}{c}{$L^-$}&\multicolumn{2}{c}{Standard}&\multicolumn{2}{c}{Wider}\\\cmidrule(lr){3-4}\cmidrule(lr){5-7}\cmidrule(lr){8-9}\cmidrule(lr){10-11}
Detector & Model & $A$ & $B$ & $A$ & $B$ & Fail & $A\to B$ & $B\to A$ & $A\to B$ & $B\to A$ \\
\midrule
AnyGrasp & Opus & 16 & 4 & 3 & 4 & 4 & 1 & 0 & 1 & 0 \\
 & Astra & 32 & 4 & 5 & 18 & 17 & 5 & 0 & 4 & 0 \\
 & Gemini & 257 & 40 & 89 & 137 & 134 & 62 & 1 & 42 & 1 \\
 & Qwen & 278 & 15 & 25 & 246 & 239 & 144 & 0 & 104 & 0 \\
\midrule
GraspGen-X & Opus & 22 & 3 & 5 & 10 & 10 & 4 & 0 & 4 & 0 \\
 & Astra & 42 & 3 & 11 & 16 & 16 & 7 & 0 & 6 & 0 \\
 & Gemini & 174 & 25 & 66 & 122 & 122 & 61 & 3 & 48 & 3 \\
 & Qwen & 240 & 5 & 15 & 188 & 187 & 138 & 0 & 107 & 0 \\
\bottomrule
\end{tabular*}
\end{table}

\noindent In Tables~\ref{tab:moves} and~\ref{tab:overlap}, $A\!\to\!B$ denotes a successful lift matching $A$ under $L^+$ and a failure matching $B$ under $L^-$. $B\!\to\!A$ requires the opposite matches and outcomes. Both matches must be unique (Appendix~\ref{app:visibility}).

\begin{table}[!ht]
\centering
\caption{Outcomes on eligible lists. Only the middle columns restrict the analysis to scenes where Direct succeeds.}\label{tab:overlap}
\small\setlength{\tabcolsep}{2.1pt}\renewcommand{\arraystretch}{1.02}
\begin{tabular*}{\linewidth}{@{\extracolsep{\fill}}llrrrrrrrrrr@{}}
\toprule
&&\multicolumn{5}{c}{Eligible lists and successful lifts}&\multicolumn{3}{c}{Direct succeeds}&\multicolumn{2}{c}{Loss fractions}\\\cmidrule(lr){3-7}\cmidrule(lr){8-10}\cmidrule(lr){11-12}
Detector & Model & $n$ & Hidden & Free & $L^+$ & $L^-$ & $n$ & $A\to B$ & $B\to A$ & Rescued & Other \\
\midrule
AnyGrasp & Opus & 536 & 464 & 464 & 465 & 464 & 467 & 1 & 0 & 6/38 & 37/498 \\
 & Astra & 536 & 455 & 452 & 469 & 453 & 453 & 2 & 0 & 7/33 & 37/503 \\
 & Gemini & 536 & 351 & 348 & 408 & 312 & 390 & 45 & 1 & 25/58 & 97/478 \\
 & Qwen & 536 & 318 & 307 & 412 & 186 & 295 & 74 & 0 & 47/89 & 202/447 \\
\midrule
GraspGen-X & Opus & 361 & 317 & 313 & 313 & 324 & 300 & 4 & 0 & 1/28 & 22/333 \\
 & Astra & 361 & 322 & 327 & 325 & 298 & 313 & 6 & 0 & 3/21 & 37/340 \\
 & Gemini & 361 & 256 & 246 & 285 & 190 & 277 & 42 & 3 & 17/43 & 96/318 \\
 & Qwen & 361 & 186 & 224 & 315 & 83 & 174 & 56 & 0 & 70/99 & 169/262 \\
\bottomrule
\end{tabular*}
\end{table}

\noindent \emph{Rescued} denotes lists where Hidden fails and Free succeeds. \emph{Other} includes all remaining lists. Loss fractions include all changes from success under $L^+$ to failure under $L^-$, irrespective of pose matches.

\clearpage
\section{Results by Benchmark}\label{app:details}

All four models receive the same proposals for each scene and detector. Table~\ref{tab:suite} reports the six policies on all nonempty lists and the four score exchanges on eligible lists only. The denominators are specific to each detector.

\begin{table}[!ht]
\centering
\caption{Successful lifts by benchmark. Underlining marks the highest count among the six policies on nonempty lists. Score exchanges are evaluated on the eligible subset.}\label{tab:suite}
\small\setlength{\tabcolsep}{1.2pt}\renewcommand{\arraystretch}{1.1}
\begin{tabular*}{\linewidth}{@{\extracolsep{\fill}}lllrrrrrrrrrrrr@{}}
\toprule
&&&\multicolumn{7}{c}{Nonempty lists}&\multicolumn{5}{c}{Score exchanges}\\\cmidrule(lr){4-10}\cmidrule(lr){11-15}
Detector & Suite & Model & $n$ & Direct & Top-1 & Select & Refine & Hidden & Free & $n$ & $L^+$ & $L^-$ & $H^+$ & $H^-$ \\
\midrule
AnyGrasp & Object & Opus & 219 & \best{211} & 103 & 148 & 137 & 207 & 202 & 170 & 162 & 163 & 163 & 161 \\
 &  & Astra & 219 & \best{206} & 103 & 142 & 140 & \best{206} & 205 & 170 & 159 & 163 & 161 & 165 \\
 &  & Gemini & 219 & \best{198} & 103 & 137 & 132 & 143 & 147 & 170 & 121 & 101 & 121 & 105 \\
 &  & Qwen & 219 & \best{122} & 103 & 114 & 119 & 113 & 117 & 170 & 121 & 79 & 103 & 101 \\
\addlinespace[3pt]
 & Spatial & Opus & 239 & 172 & 67 & 114 & 137 & \best{192} & 190 & 143 & 119 & 117 & 120 & 125 \\
 &  & Astra & 239 & \best{184} & 67 & 94 & 119 & 177 & 178 & 143 & 129 & 120 & 121 & 123 \\
 &  & Gemini & 239 & \best{167} & 67 & 89 & 90 & 112 & 105 & 143 & 114 & 61 & 97 & 74 \\
 &  & Qwen & 239 & \best{98} & 67 & 64 & 65 & 96 & 81 & 143 & 121 & 26 & 67 & 57 \\
\addlinespace[3pt]
 & TARGO & Opus & 228 & \best{181} & 128 & 136 & 152 & 163 & 171 & 136 & 103 & 106 & 110 & 104 \\
 &  & Astra & 228 & 143 & 128 & 135 & \best{152} & 149 & 147 & 136 & 102 & 89 & 89 & 85 \\
 &  & Gemini & 228 & 114 & 128 & 128 & \best{141} & 130 & 135 & 136 & 99 & 79 & 95 & 81 \\
 &  & Qwen & 228 & 79 & \best{128} & 127 & 127 & 108 & 113 & 136 & 97 & 34 & 79 & 72 \\
\addlinespace[3pt]
 & Dojo & Opus & 199 & 188 & 158 & 169 & 171 & \best{190} & 189 & 87 & 81 & 78 & 80 & 82 \\
 &  & Astra & 199 & 183 & 158 & 160 & 170 & \best{189} & 186 & 87 & 79 & 81 & 79 & 80 \\
 &  & Gemini & 199 & 149 & 158 & 168 & 166 & \best{171} & 170 & 87 & 74 & 71 & 75 & 69 \\
 &  & Qwen & 199 & 151 & 158 & 159 & 159 & \best{167} & \best{167} & 87 & 73 & 47 & 69 & 60 \\
\midrule
GraspGen-X & Object & Opus & 165 & \best{161} & 75 & 87 & 104 & 158 & 157 & 121 & 115 & 117 & 111 & 114 \\
 &  & Astra & 165 & \best{164} & 75 & 96 & 115 & \best{164} & \best{164} & 121 & 121 & 119 & 120 & 120 \\
 &  & Gemini & 165 & \best{156} & 75 & 93 & 100 & 118 & 100 & 121 & 88 & 75 & 89 & 70 \\
 &  & Qwen & 165 & \best{104} & 75 & 79 & 92 & 92 & 100 & 121 & 99 & 35 & 73 & 54 \\
\addlinespace[3pt]
 & Spatial & Opus & 226 & 160 & 159 & 186 & \best{191} & 185 & 178 & 149 & 117 & 125 & 131 & 125 \\
 &  & Astra & 226 & 185 & 159 & 173 & 191 & 180 & \best{194} & 149 & 122 & 103 & 122 & 122 \\
 &  & Gemini & 226 & 160 & 159 & 162 & 172 & \best{173} & 163 & 149 & 123 & 57 & 116 & 87 \\
 &  & Qwen & 226 & 95 & 159 & 157 & \best{168} & 120 & 157 & 149 & 136 & 22 & 95 & 95 \\
\addlinespace[3pt]
 & TARGO & Opus & 193 & \best{157} & 124 & 139 & 147 & 156 & \best{157} & 69 & 60 & 61 & 57 & 59 \\
 &  & Astra & 193 & 126 & 124 & 139 & \best{151} & 145 & 148 & 69 & 61 & 57 & 60 & 56 \\
 &  & Gemini & 193 & 102 & 124 & 133 & \best{144} & 124 & 143 & 69 & 55 & 42 & 56 & 44 \\
 &  & Qwen & 193 & 72 & 124 & 129 & \best{136} & 93 & 115 & 69 & 62 & 20 & 45 & 40 \\
\addlinespace[3pt]
 & Dojo & Opus & 72 & 66 & 54 & 56 & 59 & \best{70} & 68 & 22 & 21 & 21 & 21 & 21 \\
 &  & Astra & 72 & \best{67} & 54 & 55 & 63 & \best{67} & 66 & 22 & 21 & 19 & 20 & 20 \\
 &  & Gemini & 72 & 47 & 54 & 56 & 56 & 59 & \best{60} & 22 & 19 & 16 & 20 & 17 \\
 &  & Qwen & 72 & 50 & 54 & 52 & 53 & \best{58} & 54 & 22 & 18 & 6 & 19 & 15 \\
\bottomrule
\end{tabular*}
\end{table}

\paragraph{Robustness across scene subsets.}
Qwen exhibits the largest pooled loss when the top-ranked grasp changes, and Gemini the largest when it remains fixed. This ordering holds for both detectors under equal benchmark weighting, on the 253 scenes eligible for both detectors and on eligible lists with five proposals.

\paragraph{Model decisions and simulated executions.}
Of 43,008 model decisions, 36,805 produced new grasps for simulation, 6,163 selected proposals with known replay outcomes and 40 were invalid. Invalid decisions count as failures. We separately replayed 6,761 detector proposals, including Top-1. Select inherits the replay outcome of the chosen proposal. Direct supplies the fallback outcome, and Free provides the scored condition for the visibility comparison.

\clearpage
\subsection{Guidance Gains on Shared Scenes}\label{app:sharedsuite}

Table~\ref{tab:sharedsuite} extends Figure~\ref{fig:benefit} to all four benchmarks. Both detectors return proposals for each scene, and we evaluate their lists separately. Pooled estimates give equal weight to each of the 636 scenes.

\begin{table}[!ht]
\centering
\caption{Successful lifts on shared scenes. Underlining marks the largest positive gain (pp) per column within each group.}\label{tab:sharedsuite}
\small\setlength{\tabcolsep}{1.7pt}\renewcommand{\arraystretch}{1.09}
\begin{tabular*}{\linewidth}{@{\extracolsep{\fill}}lrlrrrrrrrrr@{}}
\toprule
&&&&\multicolumn{4}{c}{AnyGrasp}&\multicolumn{4}{c}{GraspGen-X}\\\cmidrule(lr){5-8}\cmidrule(lr){9-12}
Suite & $n$ & Model & Direct & Top-1 & Free & $\Delta_{\rm model}$ & $\Delta_{\rm detector}$ & Top-1 & Free & $\Delta_{\rm model}$ & $\Delta_{\rm detector}$ \\
\midrule
Object & 162 & Opus & 158 & 78 & 154 & $-2.5$ & $+46.9$ & 75 & 154 & $-2.5$ & $+48.8$ \\
 &  & Astra & 161 & 78 & 157 & $-2.5$ & \best{\boldmath$+48.8$} & 75 & 161 & $0.0$ & \best{\boldmath$+53.1$} \\
 &  & Gemini & 153 & 78 & 111 & $-25.9$ & $+20.4$ & 75 & 97 & $-34.6$ & $+13.6$ \\
 &  & Qwen & 103 & 78 & 95 & $-4.9$ & $+10.5$ & 75 & 97 & $-3.7$ & $+13.6$ \\
\addlinespace[5pt]
Spatial & 223 & Opus & 158 & 66 & 180 & \best{\boldmath$+9.9$} & \best{\boldmath$+51.1$} & 158 & 175 & $+7.6$ & $+7.6$ \\
 &  & Astra & 182 & 66 & 175 & $-3.1$ & $+48.9$ & 158 & 191 & $+4.0$ & \best{\boldmath$+14.8$} \\
 &  & Gemini & 158 & 66 & 102 & $-25.1$ & $+16.1$ & 158 & 161 & $+1.3$ & $+1.3$ \\
 &  & Qwen & 95 & 66 & 79 & $-7.2$ & $+5.8$ & 158 & 156 & \best{\boldmath$+27.4$} & $-0.9$ \\
\addlinespace[5pt]
TARGO & 180 & Opus & 151 & 113 & 149 & $-1.1$ & \best{\boldmath$+20.0$} & 120 & 149 & $-1.1$ & \best{\boldmath$+16.1$} \\
 &  & Astra & 123 & 113 & 128 & $+2.8$ & $+8.3$ & 120 & 141 & $+10.0$ & $+11.7$ \\
 &  & Gemini & 98 & 113 & 116 & $+10.0$ & $+1.7$ & 120 & 138 & $+22.2$ & $+10.0$ \\
 &  & Qwen & 71 & 113 & 101 & \best{\boldmath$+16.7$} & $-6.7$ & 120 & 112 & \best{\boldmath$+22.8$} & $-4.4$ \\
\addlinespace[5pt]
Dojo & 71 & Opus & 65 & 56 & 69 & $+5.6$ & \best{\boldmath$+18.3$} & 54 & 67 & $+2.8$ & \best{\boldmath$+18.3$} \\
 &  & Astra & 66 & 56 & 65 & $-1.4$ & $+12.7$ & 54 & 65 & $-1.4$ & $+15.5$ \\
 &  & Gemini & 46 & 56 & 61 & \best{\boldmath$+21.1$} & $+7.0$ & 54 & 60 & \best{\boldmath$+19.7$} & $+8.5$ \\
 &  & Qwen & 49 & 56 & 61 & $+16.9$ & $+7.0$ & 54 & 54 & $+7.0$ & $0.0$ \\
\midrule
Pooled & 636 & Opus & 532 & 313 & 552 & \best{\boldmath$+3.1$} & \best{\boldmath$+37.6$} & 407 & 545 & $+2.0$ & $+21.7$ \\
 &  & Astra & 532 & 313 & 525 & $-1.1$ & $+33.3$ & 407 & 558 & $+4.1$ & \best{\boldmath$+23.7$} \\
 &  & Gemini & 455 & 313 & 390 & $-10.2$ & $+12.1$ & 407 & 456 & $+0.2$ & $+7.7$ \\
 &  & Qwen & 318 & 313 & 336 & $+2.8$ & $+3.6$ & 407 & 419 & \best{\boldmath$+15.9$} & $+1.9$ \\
\bottomrule
\end{tabular*}
\end{table}

\begin{figure}[!ht]
\centering
\includegraphics[width=\linewidth]{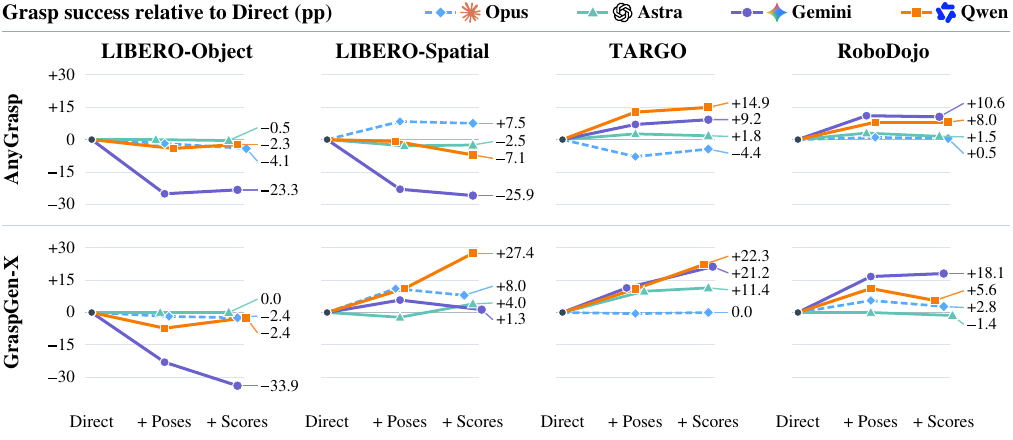}
\caption{Change in grasp success relative to Direct (pp). Hidden adds proposals and instructions. Free also reveals detector scores.}
\label{fig:split}
\end{figure}

\noindent Opus and Astra attain the two highest Free success rates on each benchmark. Qwen gains the most over Direct on TARGO, whereas Gemini gains the most on Dojo. On Object, no pairing improves on Direct. Figure~\ref{fig:split} separates the effect of presenting proposals and instructions from the effect of revealing scores, using all nonempty lists for each detector.

\end{document}